\documentclass[11pt,letterpaper]{article}

\usepackage[T1]{fontenc}
\usepackage[utf8]{inputenc}
\usepackage{times}
\usepackage{microtype}
\usepackage[top=0.95in,bottom=0.95in,left=1.0in,right=1.0in,headheight=23pt]{geometry}

\usepackage{amsmath,amssymb,amsfonts}
\usepackage{graphicx}
\usepackage{booktabs}
\usepackage{multirow}
\usepackage[table]{xcolor}
\usepackage{tabularx}
\usepackage{caption}
\usepackage{subcaption}
\usepackage{enumitem}
\usepackage{titlesec}
\usepackage{fancyhdr}
\usepackage[numbers,sort&compress]{natbib}
\usepackage[colorlinks=true,linkcolor=accent,citecolor=accent,urlcolor=accent]{hyperref}

\definecolor{accent}{RGB}{32,74,118}
\definecolor{ink}{RGB}{24,32,44}
\definecolor{muted}{RGB}{90,100,115}
\definecolor{oursrow}{RGB}{236,243,251}
\definecolor{absbg}{RGB}{246,248,251}
\definecolor{rulegray}{RGB}{205,213,224}

\newcolumntype{C}{>{\centering\arraybackslash}X}
\newcolumntype{R}{>{\raggedleft\arraybackslash}X}

\titleformat{\section}{\large\bfseries\color{ink}}{\thesection}{0.75em}{}
\titleformat{\subsection}{\normalsize\bfseries\color{ink}}{\thesubsection}{0.65em}{}
\titlespacing*{\section}{0pt}{16pt plus 3pt minus 2pt}{6pt plus 1pt}
\titlespacing*{\subsection}{0pt}{11pt plus 2pt minus 1pt}{4pt plus 1pt}

\setlist[itemize]{leftmargin=1.5em,itemsep=3pt,topsep=4pt}
\renewcommand{\headrulewidth}{0.4pt}
\renewcommand{\headrule}{\hbox to\headwidth{\color{rulegray}\leaders\hrule height \headrulewidth\hfill}}
\fancypagestyle{plain}{%
  \fancyhf{}
  \renewcommand{\headrulewidth}{0pt}
  \fancyfoot[C]{\small\color{muted}\thepage}
}

\newcommand{\ours}{ManiTok}
\newcommand{\lite}{ManiTok-S}
\newcommand{\St}{\mathbf{S}}
\newcommand{\At}{\mathbf{A}}
\newcommand{\Zt}{\mathbf{Z}}

\hypersetup{
  pdftitle={Manipulable Visual Tokens for Multimodal Language Models},
  pdfauthor={Ziyue Zeng, Yiyan Wang, Haoyuan Liu, Xun Su, Feiran Li}
}

\begin{document}
\thispagestyle{plain}

\begin{center}
  {\color{accent}\rule{\textwidth}{1.4pt}}\\[10pt]
  {\LARGE\bfseries\color{ink} Manipulable Visual Tokens for Multimodal Language Models\par}
  \vspace{10pt}
  {\color{rulegray}\rule{\textwidth}{0.5pt}}\\[12pt]
  {\normalsize\bfseries
    Ziyue Zeng$^{1,\dagger}$\quad
    Yiyan Wang$^{\dagger}$\quad
    Haoyuan Liu$^{\dagger}$\quad
    Xun Su$^{\dagger}$\quad
    Feiran Li$^{*}$
  }\\[6pt]
  {\small\color{ink}
    $^{1}$Waseda University
  }\\[4pt]
  {\small\ttfamily\color{muted}
    \href{mailto:zengziyue@fuji.waseda.jp}{zengziyue@fuji.waseda.jp}\qquad
    \href{mailto:frl1994@hotmail.com}{frl1994@hotmail.com}
  }
\end{center}

\begin{NoHyper}%
\begingroup
\renewcommand\thefootnote{}%
\footnotetext{$^{\dagger}$Work done during an internship at Huawei. \quad $^{*}$Corresponding author.}%
\footnotetext{This work has been submitted to the IEEE for possible publication. Copyright may be transferred without notice, after which this version may no longer be accessible.}%
\endgroup
\end{NoHyper}

\vspace{6pt}

\noindent\begingroup
\setlength{\fboxsep}{0pt}%
\colorbox{absbg}{%
  \begin{tabular}{@{}!{\color{accent}\vrule width 2.5pt}@{}p{\dimexpr\textwidth-2.5pt\relax}@{}}
    \hspace{11pt}\begin{minipage}{\dimexpr\textwidth-25pt\relax}
    \vspace{9pt}
    \textbf{\color{accent}Abstract.}\enspace
    Swapping two objects inside a visual token grid can place both accurately when rendered while a multimodal language model still reports their original spatial relation. Much of this gap comes from site-specific offsets stored in the tokens. Planners that reason in latent space, such as LatentUM, avoid pixel round trips yet still regenerate the whole grid every turn. We introduce \ours{}, a manipulable tokenizer that pairs position-centered semantic features with semantics-conditioned local appearance and supplies explicit coordinates at read time. One language model overwrites only changed slots in place and reuses the updated grid, while fixed decoders render pixels on demand. On 1,098 photographs, matched 0.6B readers preserve spatial reading under direct \ours{} swaps (95.5\% vs.\ 52.2\% for LatentUM) and avoid the accuracy drop of repeated pixel decoding. On mazes, a planner follows arrows it wrote itself and reaches the redirected target in 99 of 100 trials.
    \vspace{9pt}
    \end{minipage}
  \end{tabular}%
}%
\endgroup

\vspace{4pt}

\section{Introduction}
\label{sec:intro}

\begin{figure}[!t]
\centering
\includegraphics[width=0.72\textwidth]{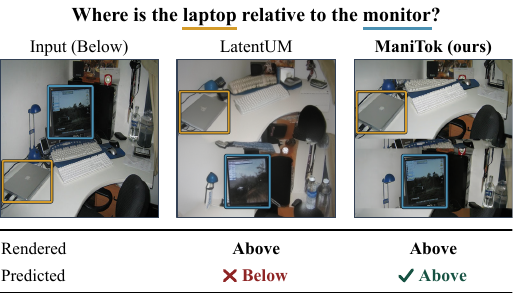}
\caption{\textbf{A correct rendering can hide an incorrect answer.} A program swaps horizontal token bands without re-encoding or position correction. Both decoders place the laptop above the monitor (COCO label \emph{tv}). All three matched 0.6B readers of \ours{} recover the new relation in both question orders. All three readers of LatentUM codes report the old one. Photo adapted from \href{https://www.flickr.com/photos/jeremyfoo/37012274/}{\emph{The Desk}} by jeremyfoo (COCO, \href{https://creativecommons.org/licenses/by/2.0/}{CC BY 2.0}).}
\label{fig:hook}
\end{figure}

A laptop sits below a monitor. When a program swaps the two horizontal token bands containing them without re-encoding or position correction (Fig.~\ref{fig:hook}), both LatentUM's decoder and ours place the laptop above the monitor, yet all three language readers we trained on LatentUM codes still answer \emph{below}. The decoder and readers inspect the same edited grid. Across 96 photographs, both pipelines place both objects accurately in every rendering, yet all three readers recover both question orders on only 39 images for LatentUM versus 88 for \ours{}. A visually accurate rendering does not mean the reader registered the swap.

Recent multimodal models bring visual intermediates inside the reasoning loop~\cite{mvot,thinkmorph,mirage,latentum}, and LatentUM~\cite{latentum} reads back its own latent predictions without rendering pixels. Even so, its planner regenerates the whole grid after each action rather than updating one grid in place. We instead study how a model can keep one grid, edit only the slots that change, and trust what it reads back on the next turn. We call a visual grid \emph{manipulable} when swapped or updated tokens convey the new spatial relation to a language reader and the new placement to a decoder without pixel round trips. Moving an object clarifies what should travel with a token versus what its destination should supply: object identity and local appearance belong to the token, whereas spatial relation should follow from its new coordinates. If a swapped token retains cues tied to its source site, its content conflicts with its new location. Replacing a swapped token's source-site mean with its destination-site mean recovers roughly four fifths of the lost spatial accuracy for UniCom and LatentUM without retraining, pointing to site-specific offsets stored inside the tokens.

We design \ours{} around this separation (Fig.~\ref{fig:overview}). Its semantic branch $\St$ subtracts per-site means from deep features before projecting into a shared space, while a conditional appearance branch $\At$ pairs frozen $\St$ with shallow features to preserve instance detail. At read time, a language model receives explicit spatial coordinates, emits an action, overwrites only changed slots in place, and reads the updated grid directly on the next turn; fixed decoders sit outside the loop and render pixels only when needed. We test the edited grid first under prescribed swaps, joint read--render audits, branch swaps, and ten-step updates on natural photographs, then in mazes where a separately trained planner reads edited boards and writes its own marks.

We make three contributions:
\begin{itemize}
\item We show that accurate rendering can mask stale spatial answers after direct token swaps, recover most of the single-swap loss for UniCom and LatentUM via site-mean correction, and find that $\St$ guides reading while $\At$ guides placement.
\item We introduce \ours{}, a manipulable tokenizer pairing position-centered semantics with conditional local appearance for sparse in-place edits and on-demand pixel rendering via fixed decoders.
\item Direct \ours{} edits keep spatial accuracy steady over ten photo updates without pixel round trips; in mazes, a planner picks an optimal first move on over 98\% of 599 swapped boards and follows redirected arrows in 99 of 100 trials with the goal fixed.
\end{itemize}

\section{Related Work}
\label{sec:related}

\textbf{Unified visual tokens.}
Chameleon~\cite{chameleon} shares a discrete codebook, Janus-Pro~\cite{januspro} decouples visual encoders and BAGEL~\cite{bagel} connects branches through shared attention. UniCom~\cite{unicom} avoids both lossy quantization and high-dimensional generation targets by compressing frozen SigLIP2~\cite{siglip2} features along the channel axis into a compact continuous grid paired with a diffusion decoder that preserves dense spatial layout for synthesis and editing. UniSpace~\cite{unispace} likewise combines semantic and reconstruction channels. These representations target static encoding and full-image generation; we test whether UniCom and LatentUM codes retain spatial meaning under direct swaps, comparing pixel edits and token swaps under the same reader.

\textbf{Visual reasoning.}
Building on visual reasoning loops~\cite{mvot,thinkmorph,mirage}, LatentUM~\cite{latentum} avoids pixel round trips by mapping images into a shared discrete semantic latent space with behavior-aligned quantization, so one model can generate and read back latent thoughts for planning and self-reflection. Even so, it regenerates the full grid at each step rather than editing one grid in place, and models can ignore latent thoughts~\cite{latents_unused} or degrade on larger boards~\cite{frozenlake_scaling}. We update only selected slots on one grid and intervene on written marks to test whether they steer later actions.

\textbf{Local updates.}
PaRDi~\cite{pardi}, Revelio~\cite{revelio} and DeltaV~\cite{deltav} study canvas revisions, sparse edits and visual state transitions, while EQ-VAE~\cite{eqvae} and CompTok~\cite{comptok} study latent equivariance and token composability, respectively. Work on object tokens~\cite{objtok_rs} instead examines how a frozen vision-language model reads image-free edits. We evaluate reading and rendering jointly on the same modified grid.

\section{A Visual State for Repeated Use}
\label{sec:method}

\begin{figure}[!t]
\centering
\includegraphics[width=\textwidth]{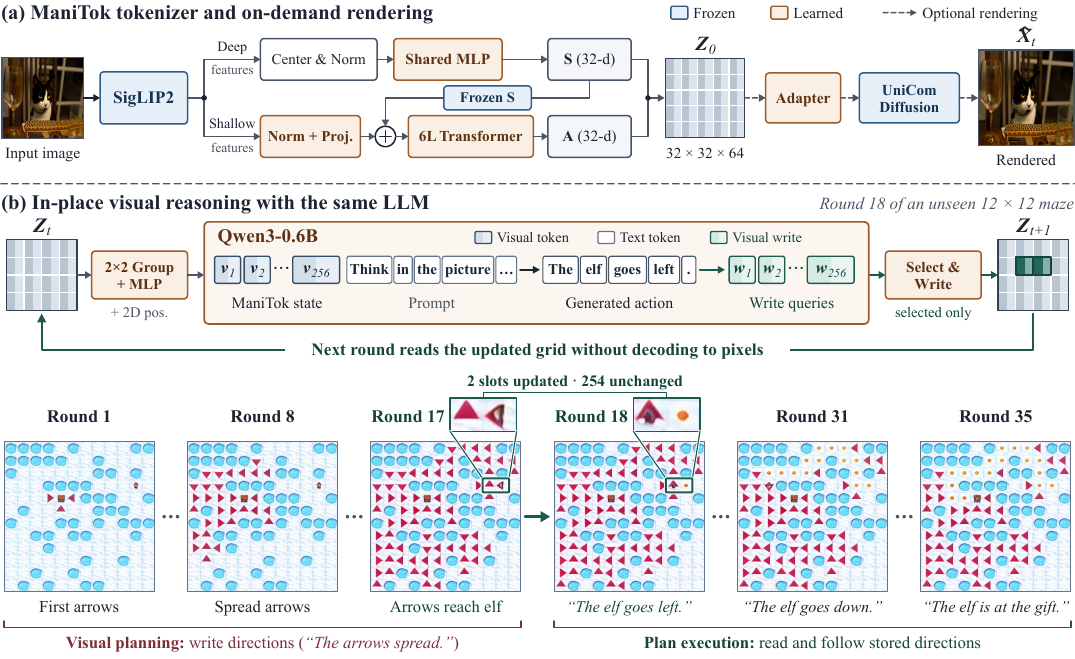}
\caption{\textbf{Encode once, update in place, render on demand.} (a) Each cell pairs deep semantic features with shallow appearance features. The rendered output is an actual UniCom diffusion reconstruction from $\Zt_0$ (photo from Fig.~\ref{fig:qual}, which also shows rendering after a token swap). (b) Six rounds from a 35-round run. The model generates an action and updates selected slots. The insets show the two slots updated in round 18 on the $16\times16$ canvas containing the $12\times12$ maze. Red arrows point toward the gift and orange dots mark visited squares. A lightweight decoder produces these views for display only.}
\label{fig:overview}
\end{figure}

\subsection{The Persistent Grid}
\label{sec:grid}

In Fig.~\ref{fig:overview}, the tokenizer encodes the initial image $x$ once into $\Zt_0=E(x)=[\St,\At]\in\mathbb{R}^{32\times32\times64}$ on a $32\times32$ grid. Each cell contains 32 semantic and 32 appearance values. We group neighboring $2\times2$ cells into one \emph{slot}, the unit the language model reads and writes. This yields 256 slots on a $16\times16$ grid, each carrying 256 continuous values (4,096 bits at half precision, or 128\,KiB for the full grid; storage and reconstruction comparisons appear in Appendix~\ref{app:data}).

At turn $t$, let $W_t$ be the set of slots to update and $\widehat{\Zt}_{t,i}$ their proposed contents. The state passed to the next turn is
\begin{equation}
  \Zt_{t+1}[i]=
  \begin{cases}
   \widehat{\Zt}_{t,i} & i\in W_t,\\
   \Zt_t[i] & i\notin W_t .
  \end{cases}
  \label{eq:write}
\end{equation}
To move a block from $j$ to $i$, we copy $\Zt_t[j]$ into $i$. To draw a new mark, a learned writer predicts the replacement values. In either case, slots outside $W_t$ remain bitwise unchanged, and the model can still attend to them on every turn.

\textbf{Two paths to the same scene.}
To verify that an in-place edit takes effect, we compare editing pixels before encoding (P) against moving stored tokens directly (T) for a spatial exchange $\pi$:
\begin{equation}
 \Zt_{\rm P}=E(\pi x),\qquad \Zt_{\rm T}=\pi E(x).
 \label{eq:paths}
\end{equation}
Path P gives the reference spatial answer and rendered placement sought under T. The two grids can differ numerically because a moved object acquires new neighbors, so our objective supervises both code and readout agreement.

\subsection{Learning What Moves with a Cell}
\label{sec:tokenizer}

\textbf{Semantic content and spatial address.}
Across unrelated images, the mean feature at each site captures recurring spatial cues from the encoder and typical scene layouts. We subtract this per-site mean before projection and supply the current coordinates when the model reads the grid.

We feed a $512\times512$ view to frozen SigLIP2 So400m~\cite{siglip2} with patch size 16. Let $h^{\rm deep}_p$ denote the deep semantic feature at cell $p$ from the final transformer block (block 27) before final layer normalization. We estimate a mean $\mu_p$ for each site over 1,024 training crops, standardize the residual with a shared channel scale $\sigma$, and apply the same network at every site:
\begin{equation}
\St_p=f_\theta\!\big((h^{\rm deep}_p-\mu_p)/\sigma\big)\in\mathbb{R}^{32},\qquad \mu_p=\mathbb{E}_x\,h^{\rm deep}_p(x),
\label{eq:s}
\end{equation}
where $f_\theta$ has two 1,024-unit hidden layers with GELU activations and a 32-dimensional output with non-affine batch normalization (2.3M parameters). Every site now shares the same feature coordinates, while centering preserves image-dependent context including cues from nearby objects.

\textbf{Learning from rearranged views.}
A temporary Transformer $r$ recovers $F$, the channel-standardized final features \emph{after} layer normalization, from the semantic grid. We create a second view $\tilde x$ by a cyclic shift, block exchange or cross-image paste. Encoding the edited image yields $S'=\St(\tilde x)$, whereas moving cells of $S=\St(x)$ directly yields $\widetilde S$ (with pasted cells taken from the donor grid). We train $r$ on both images and encourage agreement along the two paths in code space and in the features read from the moved codes. With mean squared error $\ell$, the objective is
\begin{equation}
\begin{aligned}
 \mathcal L_S &=
 \tfrac12\big[\ell(r(S),F(x))+\ell(r(S'),F(\tilde x))\big]
 +\lambda_e\mathcal L_{\rm eq}+\lambda_m\mathcal L_{\rm mov},\\
 \mathcal L_{\rm eq} &= \tfrac12\,\ell(S',\widetilde S),\qquad
 \mathcal L_{\rm mov} = \ell(r(\widetilde S),F(\tilde x)).
\end{aligned}
\label{eq:loss}
\end{equation}
The two consistency terms impose distinct requirements: $\mathcal L_{\rm eq}$ aligns moved vectors with re-encoded counterparts, whereas $\mathcal L_{\rm mov}$ asks whether the auxiliary reader can infer the features of the rearranged scene even when neighboring context shifts. After training with unit weights, we discard $r$ and freeze the semantic encoder. Section~\ref{sec:joint} evaluates training on the same views without these consistency terms (\lite{}).

\textbf{Appearance conditioned on semantics.}
Rendering a particular laptop requires its outline, color and surface detail. We condition the appearance encoder on frozen $\St$ from Stage~1 so it learns which shallow features complement that description. Let $h^{\rm shallow}_p$ denote channel-standardized shallow features from block 4 of SigLIP2. At each cell we form
\begin{equation}
 u_p = W_f\,\mathrm{LN}(h^{\rm shallow}_p)+W_s\St_p,\qquad
 \At = G_\phi(\{u_p\}_p).
 \label{eq:a}
\end{equation}
Two learned affine maps project the normalized shallow features and frozen semantic code to width 512. $G_\phi$ is a six-layer Transformer with eight attention heads and 2D rotary positions (19.8M parameters, with fixed output channel standardization). During training we also run the frozen backbone on a $1024\times1024$ view of the same crop, pairing each input cell with four shallow feature vectors in the larger view. An auxiliary eight-layer Transformer predicts those four standardized vectors per cell from $[\St,\At]$ by squared error, giving a local target at twice the spatial resolution while keeping the deployed encoder at $512\times512$. We discard this prediction head after training.

\subsection{Rendering on Demand}
\label{sec:render}

For photographs, a learned adapter maps any visual state $\Zt_t$ (initial $\Zt_0$ or an updated state) and its spatial positions to conditions for the frozen UniCom~\cite{unicom} diffusion backbone ($1024^2$, 50 steps) to render $\widehat{\mathbf{X}}_t$. We first regress to UniCom codes, then jointly train the adapter and conditioning projection by flow matching for 2,200 steps while keeping the tokenizer and diffusion backbone frozen. A FLUX VAE decodes the resulting latent, so rendering at inference is fixed and requires only $\Zt_t$ and a noise seed. For fast inspection and maze visualization (Fig.~\ref{fig:overview}(b)), a 92M-parameter lightweight decoder (12 Transformer layers and three upsampling stages) is trained with $\ell_1$ and LPIPS~\cite{lpips} losses. Both paths sit strictly outside the reasoning loop: even if a visualization blurs, the planner reads the exact continuous values it wrote. Training corpus details, data audits, and ImageNet reconstruction metrics appear in Appendix~\ref{app:data}.

\subsection{Reading and Writing with One Language Model}
\label{sec:lm}

A decision in language may require several simultaneous changes to the grid. In Fig.~\ref{fig:overview}(b), moving left means vacating one square and entering another. We let the same language model make the decision and compute both changes. Within a turn we order the sequence as
\begin{equation}
 \underbrace{v_1,\ldots,v_{256}}_{\text{visual}},\;
 \underbrace{p_1,\ldots,p_k}_{\text{prompt}},\;
 \underbrace{a_1,\ldots,a_m}_{\text{action}},\;
 \underbrace{w_1,\ldots,w_{256}}_{\text{queries}} .
 \label{eq:sequence}
\end{equation}
Here $v_1,\ldots,v_{256}$ are continuous visual tokens projected from $\Zt_t$, $p_1,\ldots,p_k$ and $a_1,\ldots,a_m$ are standard discrete text tokens in the language model's vocabulary, and $w_1,\ldots,w_{256}$ are slot-aligned continuous write queries (Fig.~\ref{fig:overview}(b)). Each query $w_i$ addresses the same slot as visual token $v_i$, allowing one short sentence to trigger parallel visual updates at several locations.

\textbf{Read the current grid.}
Before projection, we apply group-wise normalization without altering the saved grid (Appendix~\ref{app:maze}): within each feature group of width $d$ (32 each for $\St$ and $\At$, 64 for UniCom, 256 for LatentUM after codebook lookup), we standardize channels, scale to median norm $\sqrt{d}$, and compress $u = \|x\|/\sqrt{d}$ to $3\,\mathrm{asinh}(u/3)$ along the same direction. Flattening each $2\times2$ block maps 256 values through a two-layer GELU projector (2,048 hidden units) into Qwen3-0.6B~\cite{qwen3}, inserted immediately before the prompt with 2D rotary positions (and learned row/column embeddings for planning). Causal attention spans the visual tokens, prompt and generated action.

\textbf{Select where to write.}
After the action, we append one write query per slot summing the local visual vector, a shared write embedding and an encoding of the current slot state. Queries attend to the full prefix and to one another in parallel so destinations can inspect sources before updating. Averaging write-versus-keep logits $g^{\rm write}_p, g^{\rm keep}_p$ over each slot's four cells gives
\begin{equation}
 W_t=\left\{i:\ \tfrac14\sum_{p\in i}
 (g^{\rm write}_p-g^{\rm keep}_p)>0\right\}.
 \label{eq:select}
\end{equation}

\textbf{Write the next grid.}
Starting from Gaussian noise, the same Qwen3-0.6B backbone generates the selected blocks in parallel via two flow-matching query passes that reuse the cached $[v,p,a]$ prefix. The queries encode the selection mask, noisy slots and noise level. This two-step flow runs directly inside the language model---independently of the image decoders in Fig.~\ref{fig:overview}(a)---to predict replacement slot values. Predictions map back to tokenizer coordinates and commit only $W_t$ via~(\ref{eq:write}), leaving all unselected slots bitwise intact. For the next turn, we rebuild the prefix from $\Zt_{t+1}$ and the prompt, discarding earlier actions and attention caches so only grid edits persist.

\textbf{Two-phase rollout in Fig.~\ref{fig:overview}(b).}
During visual planning (rounds 1--17), the model emits ``The arrows spread.'' while propagating directional marks outward from the gift until reaching the elf. During execution (rounds 18--35), round 18 reads the mark at the elf's square and emits ``The elf goes left,'' writing a trail dot at the departure square and moving the elf left while leaving the remaining 254 slots on the $16\times16$ grid bitwise unchanged.

\textbf{Learning to act and write.}
Each local edit training example covers one round and supervises one action sentence plus either slot selection (60\%) or replacement values at target sites (40\%); at inference the model makes both decisions. After step 800, we replace eligible input slots with probability 0.5 using classifier-verified predictions from the model itself (Appendix~\ref{app:maze}).

\section{Experiments}
\label{sec:exp}

We train the shared \ours{} tokenizer once on 75,161 crops from 70,117 images (LSDIR~\cite{lsdir}, MLIC-Train-100K~\cite{mlicpp}, Flickr2K~\cite{flickr2k}, DIV2K~\cite{div2k}; Appendix~\ref{app:data}) and freeze it across all experiments. Natural photographs hold the edit fixed so we can compare representations, diagnose mechanisms, and measure multi-step durability; mazes then verify whether a separately trained planner acts on edited boards and its own written marks.

\subsection{Direct Token Exchange and Site-Specific Offsets}
\label{sec:exchange}

\textbf{Paired photo test and matched readers.}
Blind multi-run AI screening of 1,600 COCO~\cite{coco} photographs without people yielded 1,098 unambiguous spatial relations (95.1\% agreement, $\kappa=0.88$ on 144 double-screened items). A program swaps two disjoint bands containing two named objects (averaging $\sim$70\% of the grid), reversing the vertical relation on 538 photos and the horizontal relation on 560. Of 304 photos also separated along the orthogonal axis, 203 fit equal disjoint bands there and form a three-change sequence (swap axis 1, swap axis 2, undo axis 1). We weight axes equally and require both object orders correct (two questions per single swap, 25\% uniform chance; all twelve answers for three changes). For each representation and seed, we fine-tune Qwen3-0.6B-Base~\cite{qwen3} and its projector for three epochs on the same 115,405 unmodified COCO photos (identical batch order per seed; hyperparameters in Appendix~\ref{app:maze}). We also report VQAv2~\cite{vqav2}, CIDEr~\cite{cider} and POPE~\cite{pope}.

\begin{table*}[!t]
\centering
\small
\setlength{\tabcolsep}{4pt}
\caption{\textbf{Spatial accuracy after direct token swaps.} Matched 0.6B readers trained on unmodified photos. P swaps pixels and re-encodes, T swaps tokens directly, and C corrects moved vectors for site offsets via~(\ref{eq:correct}). Single swaps score both question orders on 1,098 photos; three changes require all 12 answers on 203 photos. Top block averages 3 runs; internal baselines average 2 runs. Spatial scores are percentages.}
\label{tab:main}
\begin{tabularx}{\textwidth}{Xcc*{9}{r}}
\toprule
 & Values & & \multicolumn{3}{c}{Reading} & \multicolumn{3}{c}{One swap} & \multicolumn{3}{c}{Three changes} \\
\cmidrule(lr){4-6}\cmidrule(lr){7-9}\cmidrule(lr){10-12}
Representation & per slot & Runs & VQAv2 & CIDEr & POPE & P & T & C & P & T & C \\
\midrule
UniCom code~\cite{unicom}      & 256 floats & 3 & 70.9 & 117.8 & 84.4 & 90.9 & 46.7 & 83.9 & 64.9 & 6.4 & 56.2 \\
LatentUM codes~\cite{latentum} & 88 bits    & 3 & \textbf{75.3} & \textbf{126.2} & 86.0 & 95.3 & 52.2 & 87.0 & 77.5 & 17.7 & 59.8 \\
\rowcolor{oursrow}
\ours{}                        & 256 floats & 3 & 73.4 & 125.4 & \textbf{86.2} & \textbf{96.1} & \textbf{95.5} & \textbf{95.6} & \textbf{81.3} & \textbf{80.0} & \textbf{81.5} \\
\midrule
PCA + $\At$ (no centering)     & 256 floats & 2 & 71.1 & 120.7 & 84.8 & 91.5 & 84.8 & 92.1 & 65.3 & 54.0 & 68.5 \\
\lite{} ($\St$ only, $\lambda_{e,m}=0$) & 128 floats & 2 & 75.2 & 129.9 & 86.8 & 97.6 & 94.5 & 95.3 & 87.0 & 84.3 & 86.5 \\
\bottomrule
\end{tabularx}
\end{table*}

\textbf{Moving tokens directly.}
In Table~\ref{tab:main}, LatentUM leads on VQAv2 (75.3), yet its spatial accuracy falls from 95.3\% (P) to 52.2\% (T), losing 43.1 points; UniCom falls from 90.9\% to 46.7\% ($-44.2$ points). Under \ours{}, matched readers move from 96.1\% to 95.5\% ($-0.6$ points, 95\% interval $[-2.1,0.8]$; P and T both succeed on 94.1\% of items, P alone on 2.0\% and T alone on 1.4\%). Over three changes on 203 photos, direct \ours{} updates hold 80.0\% (within 1.3 points of P), versus 17.7\% for LatentUM and 6.4\% for UniCom.

\textbf{Native 4B reader and raw backbone controls.}
To test whether switching to a matched 0.6B reader causes the failure, we evaluate the released, frozen LatentUM-Base 4B model directly without fine-tuning. Its discrete accuracy falls from 89.2\% to 32.9\% vertically and 98.9\% to 33.4\% horizontally under direct swaps, and recovers once site offsets are corrected (Appendix~\ref{app:uncertainty}). Likewise, a matched 0.6B run fed raw SigLIP2 features (4,608 channels/slot, 77.9 VQAv2) drops to 20.2\% on photos that both raw features and \ours{} read correctly before and after a pixel swap, compared with 97.6\% for \ours{}. Position correction lifts raw features to 74.3\%, showing that the offset conflict predates learned compression.

\textbf{Site-specific offsets and position correction.}
When a token moves from site $q$ to site $p$, its vector $z_q$ retains cues typical of $q$. Letting $M$ collect the mean code $m_p$ at each site (estimated over 8,192 training photos; 64-channel means at $32\times32$ for \ours{}/UniCom and 256-d means at $16\times16$ after codebook lookup for LatentUM), the deviation at $p$ splits as $z_q-m_p=(z_q-m_q)+(m_q-m_p)$. Canceling the location-only shift while keeping the reader fixed defines the corrected move (C),
\begin{equation}
 \mathcal C_\pi(\Zt)=\pi(\Zt-M)+M,\qquad
 [\mathcal C_\pi(\Zt)]_p=z_q-m_q+m_p ,
 \label{eq:correct}
\end{equation}
which leaves unmoved sites untouched and composes cleanly across sequential moves ($\mathcal{C}_\rho(\mathcal{C}_\pi(\Zt))=\mathcal{C}_{\rho\circ\pi}(\Zt)$). Without retraining, C lifts UniCom from 46.7\% to 83.9\% and LatentUM from 52.2\% to 87.0\% (Fig.~\ref{fig:qual}(b)), recovering roughly four fifths (84.2\% and 80.8\%) of the single-exchange loss relative to P, while \ours{} remains flat (95.5\% to 95.6\%). Even after C (or after pre-centering LatentUM embeddings prior to reader training), residual gaps remain over one and three changes (Appendix~\ref{app:uncertainty}). Unlike~(\ref{eq:correct}), which requires tracking every source coordinate, \ours{} centers deep features once in~(\ref{eq:s}) so a move simply copies stored values.

\subsection{Joint Reading, Rendering, and Architecture Mechanisms}
\label{sec:joint}

\begin{figure}[!t]
\centering
\includegraphics[width=\textwidth]{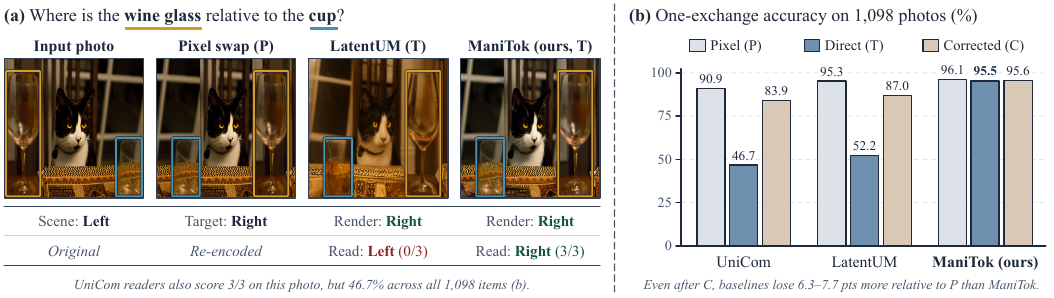}
\caption{\textbf{Reading and rendering the same state.} (a) A program exchanges two vertical bands in \href{https://www.flickr.com/photos/cyrusbulsara/3179123730/}{\emph{basil dines}} by cyrusbulsara (COCO, \href{https://creativecommons.org/licenses/by/2.0/}{CC BY 2.0}, adapted). LatentUM and our adapted UniCom diffusion decoder render the exchanged states. Reader counts require both question orders correct. (b) Across 1,098 photos, correcting source and destination site means recovers roughly four fifths of the single-exchange accuracy loss.}
\label{fig:qual}
\end{figure}

\textbf{Correct rendering hides stale spatial reading.}
We sample 48 vertical and 48 horizontal photographs from the 1,098 test set (seed 1225) and render the exact exchanged states given to the readers (fixed noise seed 1000; \ours{} adapter + UniCom diffusion at $1024^2$ for 50 steps; LatentUM decoder at $448^2$ for 25 steps, guidance 1). A rendering passes placement if the exchanged bands together achieve higher PSNR against the edited target than against the original \emph{and} both destination crops ($288^2$) match the incoming objects more closely than prior occupants in SSCD~\cite{sscd} similarity (absolute rendering PSNR in Appendix~\ref{app:photoextra}).

Table~\ref{tab:joint} shows that both diffusion pipelines place both exchanged objects accurately on all 96/96 photos under direct exchange, yet all three matched readers pass both question orders on 88/96 photos with \ours{} versus only 39/96 with LatentUM (paired breakdown: 37 both, 51 \ours{} alone, 2 LatentUM alone, 6 neither; split by axis: 42 vs.\ 30 vertically and 46 vs.\ 9 horizontally). On the 81 photos where both codes pass jointly under pixel re-encoding P, direct swaps pass on all 81 with \ours{} versus 36 with LatentUM (67 after C). On 20/96 photos with LatentUM---versus 1/96 with \ours{}---all six answers insist on the original relation despite the correctly rendered swap. Position correction C retains all 39 LatentUM successes and adds 34 more (73/96 total, cutting all-six-old cases to 4), flipping all three LatentUM readers from Left to Right in Fig.~\ref{fig:qual}(a) on an already correctly rendered scene.

\begin{table}[!t]
\centering
\small
\begin{minipage}[t]{0.55\textwidth}
\centering
\caption{\textbf{Joint reading and rendering on 96 photos.} \emph{Placed} counts passing generative renders; 1225--1227 count joint success per matched reader; \emph{All} requires placement and all six answers correct; \emph{Old} counts all six answers reporting the pre-swap relation.}
\label{tab:joint}
\setlength{\tabcolsep}{3.5pt}
\begin{tabularx}{\textwidth}{Xl*{6}{r}}
\toprule
Code & Path & Placed & 1225 & 1226 & 1227 & All & Old \\
\midrule
\ours{}  & P & 96 & 89 & 89 & 92 & 85 & 1 \\
LatentUM & P & 95 & 91 & 91 & 91 & 88 & 0 \\
\midrule
\rowcolor{oursrow}
\ours{}  & T & 96 & 90 & 91 & 90 & \textbf{88} & \textbf{1} \\
LatentUM & T & 96 & 46 & 55 & 55 & 39 & 20 \\
LatentUM & C & 96 & 81 & 81 & 79 & 73 & 4 \\
\bottomrule
\end{tabularx}
\end{minipage}\hfill
\begin{minipage}[t]{0.42\textwidth}
\centering
\caption{\textbf{Branch interventions on the same 96 photos.} One fixed reader and lightweight decoder both receive all 64 channels while only one branch moves.}
\label{tab:branches}
\setlength{\tabcolsep}{4pt}
\begin{tabularx}{\textwidth}{Xrrr}
\toprule
Exchanged branch & Read & Placed & Both \\
\midrule
Semantic $\St$ only   & 90 &  0 &  0 \\
Appearance $\At$ only &  0 & 96 &  0 \\
\rowcolor{oursrow}
\textbf{\ours{} (both)} & \textbf{90} & \textbf{96} & \textbf{90} \\
\bottomrule
\end{tabularx}
\end{minipage}
\end{table}

\textbf{Functional division between $\St$ and $\At$.}
Swapping one branch at a time on the same 96 photos while feeding all 64 channels to one fixed reader and lightweight decoder separates their roles (Table~\ref{tab:branches}). Moving only $\St$ gives 90/96 correct readings and 0/96 placements; moving only $\At$ gives the reverse (0/96 readings, 96/96 placements); moving both gives 90/96 joint successes. Across all 1,098 photos, spatial reading follows $\St$ (1,043 correct when only $\St$ moves vs.\ 2 when only $\At$ moves) and stays at 92.8\%/97.9\% even when $\At$ is zeroed (Appendix~\ref{app:photoextra}).

\textbf{Key tokenizer ablations.}
Grid site accounts for 41\% of feature variance in UniCom and 9\% in raw SigLIP2, versus 0.5\% in $\St$ and 3.3\% in $\At$ for \ours{}. Table~\ref{tab:abl} tests \ours{}'s design choices one at a time. In semantic-only \lite{}, per-site centering lowers site-explained variance from 73.9\% to 1.8\% and trims single-swap loss from 4.6 to 2.8 points (versus 6.7 points for uncentered PCA+$\At$ in Table~\ref{tab:main}). Dropping the consistency terms (\lite{}) raises semantic-only VQAv2 by 1.4 points ($[1.0,1.8]$) with a 0.8-point shift in swap loss ($[-1.3,2.9]$). Scaling $\St$ and $\At$ separately avoids a 9-point VQAv2 drop (73.4 vs.\ 64.4), and whitening $\St$ at reader input lifts VQAv2 to 74.8 without hurting swap accuracy.

\begin{table}[!t]
\centering
\small
\caption{\textbf{Controlled tokenizer ablations.} Arrows show control $\rightarrow$ variant ($\Delta=\mathrm{T}-\mathrm{P}$ in points). Rows 1--2 read $\St$ alone (Row 2 starts from \lite{}); Rows 3--4 read both branches. Row 1 averages two runs; Rows 2--4 use one matched seed.}
\label{tab:abl}
\begin{tabularx}{0.78\textwidth}{Xcc}
\toprule
Ablated change & VQAv2 & $\Delta = \mathrm{T}-\mathrm{P}$ \\
\midrule
1.\; Drop consistency losses (\lite{}) & $73.9 \rightarrow 75.2$ & $-2.2 \rightarrow -3.0$ \\
2.\; Omit per-site centering (\lite{}) & $75.4 \rightarrow 75.5$ & $-2.8 \rightarrow -4.6$ \\
3.\; Scale $\St$ and $\At$ jointly     & $73.4 \rightarrow 64.4$ & --- \\
4.\; Whiten $\St$ at reader input      & $73.4 \rightarrow 74.8$ & $-1.8 \rightarrow -1.9$ \\
\bottomrule
\end{tabularx}
\end{table}

\subsection{Ten Sequential Updates Without Pixel Round Trips}
\label{sec:repeated}

On the same 1,098 photos, we feed each edited grid into the next turn over ten steps: swapping object bands at steps 1, 6 and 8, and copying $3\times3$ background blocks to disjoint background regions at the other seven steps. We compare direct token updates (T) against a pixel round-trip loop (L) that decodes with the lightweight decoder, edits pixels and re-encodes every step, alongside a pixel reference (P) that accumulates edits in pixels and encodes once per checkpoint.

Scoring all 2,804 individual questions per checkpoint (target-axis questions plus orthogonal-axis questions on the 304 eligible photos), Table~\ref{tab:ten} shows that direct updates remain within 1.1 points of P through step 10 (96.5\% vs.\ 97.4\%; semantic-only \lite{} mirrors this pattern at 98.2 / 96.9 / 84.3 for P / T / L). By step 10, pixel round trips trail direct updates by 13.7 points (95\% paired interval $[11.9,15.6]$), while decoder PSNR falls from 26.96 to 19.59\,dB compared with 26.10\,dB for direct updates. Direct-update discrepancies stay concentrated near pasted seams ($-4.44$\,dB within 4 pixels versus $-0.51$\,dB farther away). Additional natural-photo tests on object covering and autonomous multi-turn selection appear in Appendix~\ref{app:photoextra}.

\begin{table}[!t]
\centering
\small
\caption{\textbf{Ten repeated updates on 1,098 photos.} One \ours{} reader (seed 1225) answers 2,804 individual questions per checkpoint. Center: lightweight decoder PSNR (dB) at $448^2$ against edited pixels. Right: T minus P PSNR (dB) by distance to a pasted boundary.}
\label{tab:ten}
\setlength{\tabcolsep}{4pt}
\begin{tabularx}{\textwidth}{c*{3}{C}*{3}{C}*{3}{C}}
\toprule
 & \multicolumn{3}{c}{Spatial accuracy (\%)} & \multicolumn{3}{c}{Decoder PSNR (dB)} & \multicolumn{3}{c}{Seam $\Delta$PSNR (T$-$P)} \\
\cmidrule(lr){2-4}\cmidrule(lr){5-7}\cmidrule(lr){8-10}
Step & P & \textbf{Direct (T)} & Loop (L) & P & \textbf{Direct (T)} & Loop (L) & $<4$\,px & $4$--$14$\,px & Farther \\
\midrule
1  & 97.5 & \textbf{96.4} & 96.9 & 28.33 & \textbf{27.41} & 26.96 & $-4.43$ & $-2.20$ & $-0.21$ \\
3  & 97.3 & \textbf{96.4} & 96.1 & 28.22 & \textbf{26.93} & 24.38 & $-4.43$ & $-2.29$ & $-0.33$ \\
5  & 97.4 & \textbf{96.3} & 93.4 & 28.14 & \textbf{26.55} & 22.51 & $-4.45$ & $-2.38$ & $-0.41$ \\
\rowcolor{oursrow}
10 & 97.4 & \textbf{96.5} & 82.8 & 28.01 & \textbf{26.10} & 19.59 & $-4.44$ & $-2.45$ & $-0.51$ \\
\bottomrule
\end{tabularx}
\end{table}

\subsection{Acting on Edited and Self-Written Visual Grids}
\label{sec:maze}

We next test whether a language model sharing the frozen \ours{} tokenizer acts on edited grids and uses one grid as an in-place visual scratchpad over dozens of turns without pixel decoding.

\textbf{From answers to actions on 599 mazes.}
Mirroring our photo swap test, we evaluate a separately trained 0.6B planner on 599 $8\times8$ mazes with action history cleared. We swap the agent with a free square chosen so that every optimal first move changes. Under the direct movement strategy, direct token swaps match pixel re-encoding closely across both runs (99.0\% / 98.3\% vs.\ 99.0\% / 98.5\%, Table~\ref{tab:maze}(a); Appendix~\ref{app:latmaze}).

\textbf{Writing and following persistent visual marks.}
Each maze square maps to one slot ($2\times2$ cells) on the $16\times16$ grid (Fig.~\ref{fig:overview}(b)). Two 0.6B runs train on sizes $3\times3$ to $6\times6$ with equal per-mode sample budgets (84,000 sampled examples each; full protocol in Appendix~\ref{app:maze}). At inference, each turn receives only the updated grid and prompt without environment-supplied board corrections. We evaluate on 800 unseen detour mazes ($n \in \{8,10,12,16\}$, 200 per size, constructed so greedy walking fails). Table~\ref{tab:maze}(b) compares the three visual-state update modes trained in the same model. Writing reverse-BFS arrows into the grid solves 92.5\% of boards (88.1\% and 96.9\% across runs; 92.4\% shortest paths). Moving the agent in place without marks solves 64.7\%, and rewriting the whole grid each turn solves 46.1\% (full regeneration already degrades at size 6 and collapses on larger grids). Appendices~\ref{app:maze}--\ref{app:latmaze} report mid-run board revisions, symbolic baselines, and cross-framework controls.

\textbf{Causal arrow redirection.}
In 100 trials (sizes 8, 10 and 12, Run~1) we keep the gift fixed and replace the planner's written arrows with a route leading to another square. In 99 of them the planner reaches that square in the exact prescribed number of moves, so it follows the arrows on the grid rather than replanning from the goal.

\begin{table}[!t]
\centering
\small
\caption{\textbf{Edited and self-written visual grids in mazes.} (a) Optimal first-move accuracy on 599 $8\times8$ boards after swapping the agent to change optimal moves (history cleared). (b) Closed-loop success (\%) on 800 unseen detour mazes across visual-state update modes trained in the same 0.6B model with equal 84k per-mode budgets (two runs), plus causal arrow redirection (100 trials, goal fixed, Run~1).}
\label{tab:maze}
\begin{tabularx}{0.82\textwidth}{X*{5}{r}}
\toprule
\multicolumn{2}{l}{(a) Prescribed agent swap (599 boards)} & \multicolumn{2}{r}{Run 1} & \multicolumn{2}{r}{Run 2} \\
\midrule
Pixel swap + re-encode (P) & & \multicolumn{2}{r}{99.0\%} & \multicolumn{2}{r}{98.5\%} \\
\rowcolor{oursrow}
\textbf{Direct token swap (T)} & & \multicolumn{2}{r}{\textbf{99.0\%}} & \multicolumn{2}{r}{\textbf{98.3\%}} \\
\midrule
\multicolumn{1}{l}{(b) Closed-loop grid (800 detours)} & $8^2$ & $10^2$ & $12^2$ & $16^2$ & Mean \\
\midrule
Whole grid rewritten & 68.2 & 58.0 & 52.5 & 5.5 & 46.1 \\
Agent moved in place & 92.3 & 76.5 & 64.0 & 26.0 & 64.7 \\
\rowcolor{oursrow}
\textbf{Arrows written in place} & \textbf{99.8} & \textbf{99.5} & \textbf{99.2} & \textbf{71.5} & \textbf{92.5} \\
\midrule
\rowcolor{oursrow}
\textbf{Causal arrow redirection} & \multicolumn{5}{r}{\textbf{99 / 100} follow altered route} \\
\bottomrule
\end{tabularx}
\end{table}

\section{Discussion and Conclusion}
\label{sec:conclusion}

Swapping a visual token can produce an accurate rendering while leaving a language reader tied to the object's original location. Replacing source-site means with destination-site means recovers most of the lost single-swap spatial accuracy across both UniCom and LatentUM without retraining; a visual grid meant for editing should therefore separate portable object content from explicit spatial address.

\ours{} puts this separation into a writable grid: centered semantic features guide language reading, conditional local appearance guides rendering, spatial answers stay stable across ten direct updates, and one language model acts on edited grids and follows its own written marks across dozens of turns without intermediate pixel decoding. While maze squares align with individual slots, objects in cluttered natural photographs span multiple slots and leave contextual cues beyond their boundaries; extending autonomous region selection and contextual revision to open-ended multi-turn photo editing remains an open problem (extended object-covering and autonomous-dialogue analyses appear in Appendix~\ref{app:photoextra}).

\begingroup
\small
\bibliographystyle{IEEEtran}
\bibliography{refs}
\endgroup

\clearpage
\appendix
\section{Training Data Audit, Capacity, and ImageNet Reconstruction}
\label{app:data}

\textbf{Tokenizer training data and audit.}
We train the shared tokenizer once on 75,161 crops of size $1024^2$ drawn from 70,117 images across LSDIR~\cite{lsdir}, MLIC-Train-100K~\cite{mlicpp}, Flickr2K~\cite{flickr2k} and DIV2K~\cite{div2k} (Table~\ref{tab:data}). The semantic branch trains for 6,000 steps (batch size 32 pairs); the appearance encoder and lightweight decoder initialize from a PCA-semantics checkpoint and train for 12,000 steps (batch size 8) and 6,000 steps (batch size 16), respectively. Auditing filenames in MLIC-Train-100K against our COCO reader evaluation set and 1,600 exchange candidates reveals zero overlapping filenames; in addition, every retained source image has a short side of at least 768 pixels, whereas distributed COCO images have a long side of at most 640 pixels. MLIC sources include 175 ImageNet validation images (0.35\% of Table~\ref{tab:reconstruction}).

\textbf{Storage capacity and reconstruction trade-off.}
Each reader receives 256 slots. For \ours{}, one slot stores four 64-channel cells (4,096 bits at half precision, or 128\,KiB per image), whereas LatentUM packs eight 11-bit indices per slot (88 bits, or 2.75\,KiB per image)---a $46.5\times$ difference in stored grid content excluding shared weights and attention caches. Table~\ref{tab:reconstruction} benchmarks the lightweight decoder on 50,000 ImageNet~\cite{imagenet} validation center crops (resizing to $1024^2$ before \ours{} and area-averaging back, versus the MSE-finetuned SD-VAE~\cite{ldm} posterior mode using RGB PSNR, uniform $7\times7$ SSIM, VGG LPIPS~\cite{lpips}, and 2,048-d Inception rFID). At $512^2$, SD-VAE achieves stronger pixel-level fidelity with a quarter of the stored scalars; \ours{} prioritizes in-place semantic manipulability and iterative reuse.

\begin{table}[!ht]
\centering
\small
\begin{minipage}[t]{0.41\textwidth}
\centering
\caption{Training crops for the shared frozen tokenizer. Photo readers train separately on unmodified COCO photographs.}
\label{tab:data}
\begin{tabularx}{\textwidth}{Xrr}
\toprule
Source & Images & Crops\\
\midrule
LSDIR~\cite{lsdir} & 52,624 & 52,776\\
MLIC-Train-100K~\cite{mlicpp} & 14,046 & 18,938\\
Flickr2K~\cite{flickr2k} & 2,650 & 2,650\\
DIV2K~\cite{div2k} & 797 & 797\\
\midrule
Total & 70,117 & 75,161\\
\bottomrule
\end{tabularx}
\end{minipage}\hfill
\begin{minipage}[t]{0.56\textwidth}
\centering
\caption{ImageNet~\cite{imagenet} validation (50,000 center crops). PSNR (dB) and SSIM favor larger scores; LPIPS and rFID favor smaller scores.}
\label{tab:reconstruction}
\setlength{\tabcolsep}{4pt}
\begin{tabularx}{\textwidth}{lXrrrrr}
\toprule
Side & Code & Scalars & PSNR & SSIM & LPIPS & rFID\\
\midrule
\rowcolor{oursrow}
256 & \ours{} & 65,536 & 29.61 & .892 & .115 & 1.72\\
256 & SD-VAE & 4,096 & 25.69 & .738 & .138 & .74\\
\rowcolor{oursrow}
512 & \ours{} & 65,536 & 27.36 & .789 & .194 & 1.34\\
512 & SD-VAE & 16,384 & 27.98 & .781 & .140 & .26\\
\bottomrule
\end{tabularx}
\end{minipage}
\end{table}

\section{Native 4B Reader, Position Controls, and Per-Seed Uncertainty}
\label{app:uncertainty}

\textbf{Native LatentUM-Base 4B reader.}
We evaluate the released, frozen LatentUM-Base 4B language model directly on all 1,098 photos without fine-tuning, exchanging its 256 visual positions before the quantizer output projection (discrete codes) or MLP projector (continuous features) on one $448^2$ image. For each object order we present both direction-word orders, sum first-token probabilities over lowercase and capitalized forms, and sum log probabilities across prompts. Table~\ref{tab:own} shows sharp drops under direct exchange for both discrete and continuous inputs, and strong recovery under site-mean correction $C^*$ (estimated from the original test images for this diagnostic).

\textbf{Additional position controls and residual losses.}
Relative to direct \ours{}, the additional loss from P after correction C is still 7.7 points ($[4.1,11.2]$) for LatentUM and 6.3 ($[2.9,9.8]$) for UniCom on one exchange, and 16.4 ($[5.8,27.0]$) and 7.4 ($[-2.2,17.0]$) over three changes. Restricting each seed to items solved under O and P by all three codes yields T scores of 98.6\% (\ours{}), 56.6\% (LatentUM) and 49.4\% (UniCom), with C lifting the latter two to 91.3\% and 91.0\%. Subtracting each slot's mean from LatentUM embeddings \emph{before} training two new readers gives P/T scores of 96.0/87.9 on one exchange and 84.0/64.5 over three changes, still incurring 7.5 and 18.2 points more drop from P than \ours{}.

\textbf{Uncertainty estimation.}
For cross-run contrasts and confidence intervals in Section~\ref{sec:exchange}, we draw 2,000 within-axis bootstrap resamples keeping predictions on each photo together, add a pooled within-row training variance divided by the number of runs per row ($t=2.36$, pooling baseline T rows, baseline C rows, and the remaining \ours{}, PCA and pre-centered LatentUM rows separately). Table~\ref{tab:drop} reports individual-seed spatial accuracy drops relative to P.

\begin{table}[!ht]
\centering
\small
\begin{minipage}[t]{0.50\textwidth}
\centering
\caption{Frozen native LatentUM-Base 4B reader on all 1,098 photos (no fine-tuning). O: original image; P, T: reversed relation; $C^{*}$: test-pool site correction.}
\label{tab:own}
\setlength{\tabcolsep}{3.5pt}
\begin{tabularx}{\textwidth}{Xl*{5}{r}}
\toprule
Input & Axis & $n$ & O & P & T & $C^{*}$ \\
\midrule
Discrete & Vert. & 538 & 99.4 & 89.2 & 32.9 & 77.7\\
Discrete & Horiz. & 560 & 99.1 & 98.9 & 33.4 & 96.2\\
Continuous & Vert. & 538 & 99.1 & 90.5 & 24.9 & 77.9\\
Continuous & Horiz. & 560 & 99.3 & 98.6 & 18.8 & 98.0\\
\bottomrule
\end{tabularx}
\end{minipage}\hfill
\begin{minipage}[t]{0.47\textwidth}
\centering
\caption{Spatial accuracy loss relative to P (percentage points) per training seed. Positive values indicate a drop.}
\label{tab:drop}
\setlength{\tabcolsep}{3.5pt}
\begin{tabularx}{\textwidth}{lX*{3}{r}}
\toprule
Test & Code & 1225 & 1226 & 1227\\
\midrule
One & \ours{}       &  1.8 & $-0.1$ &  0.2\\
    & LatentUM      & 50.2 &  40.5  & 38.6\\
    & LatentUM + C  &  8.6 &   8.5  &  7.7\\
    & UniCom        & 36.1 &  48.5  & 48.0\\
    & UniCom + C    &  3.7 &   8.4  &  8.8\\
\midrule
Three & \ours{}     &  3.9 & $-1.0$ &  1.0\\
      & LatentUM    & 63.5 &  58.2  & 57.6\\
      & LatentUM + C& 17.7 &  22.2  & 13.3\\
      & UniCom      & 47.3 &  61.1  & 67.0\\
      & UniCom + C  &  2.9 &  10.8  & 12.3\\
\bottomrule
\end{tabularx}
\end{minipage}
\end{table}

\section{Additional Natural-Photo Controls}
\label{app:photoextra}

\textbf{Generative rendering fidelity and 1,098-photo hybrid branch check.}
Table~\ref{tab:photopsnr} reports absolute PSNR at $448^2$ for the 96 generative renders per condition in Table~\ref{tab:joint}; both pipelines pass all 96 relative placement checks despite differing reconstruction errors. Table~\ref{tab:hybrid} extends the 96-photo branch swap (Table~\ref{tab:branches}) across all 1,098 photos for one fixed full-state reader and shows that spatial reading follows $\St$ even when $\At$ is zeroed or comes from a different path. In the centering ablation of Table~\ref{tab:abl}, post-hoc correction C recovers 3.2 points without centering vs.\ 0.4 with it (paired difference 2.8, $[1.5,4.3]$). Retraining an appearance branch and lightweight decoder for \lite{} yields 24.08 vs.\ 24.07\,dB PSNR and 94.6\% vs.\ 95.5\% joint accuracy.

\textbf{Covering an object.}
When we overwrite the second object on 942 eligible photos with an equal-sized background patch, Table~\ref{tab:absence} shows that every reader variant reports absence less often after a direct token overwrite than after a pixel overwrite (53.0\% vs.\ 60.9\% for \ours{}, compared with 97.5\% for categories never present), even though lightweight renderings favor the background patch in every case (mean PSNR 26.8 vs.\ 9.8\,dB). Residual contextual cues outside the overwritten patch can therefore mask object removal just as site offsets mask object motion.

\textbf{Autonomous natural-photo dialogues.}
Testing a separate writing model on 161 five-turn natural-photo dialogues (where each turn predicts affected cells from a language instruction and feeds the edited grid to the next turn), strict turn-by-turn checks (90\% target coverage, $\le 10\%$ collateral edits on another object, $\le \max(10\%\text{ target}, 2\%\text{ grid})$ elsewhere) yield 29.8\% full-dialogue success at 0.6B and 32.9\% at 1.7B (50.3\% and 50.9\% when relaxing coverage to 80\% and doubling collateral budgets). Autonomously selecting both an object and its affected context on cluttered photographs remains an open challenge.

\begin{table}[!ht]
\centering
\small
\begin{minipage}[t]{0.47\textwidth}
\centering
\caption{Hybrid branch inputs on all 1,098 photos (fixed full-state reader, seed 1225). O: unchanged, T: direct swap, P: re-encoded, 0: zeroed $\At$.}
\label{tab:hybrid}
\setlength{\tabcolsep}{4pt}
\begin{tabularx}{\textwidth}{Xrr}
\toprule
Inputs $(\St,\At)$ & Vert.\ (\%) & Horiz.\ (\%) \\
\midrule
(P, P) & 92.9 & 99.3 \\
(T, T) & 90.1 & 98.4 \\
(T, O) & 91.4 & 98.4 \\
(O, T) &  0.0 &  0.4 \\
(T, P) & 89.8 & 98.6 \\
(P, T) & 92.4 & 98.9 \\
(T, 0) & 92.8 & 97.9 \\
\bottomrule
\end{tabularx}
\end{minipage}\hfill
\begin{minipage}[t]{0.50\textwidth}
\centering
\caption{Object covering on 942 photos: readers reporting absence (\%) after replacing an object with a background patch (W: input whitening).}
\label{tab:absence}
\setlength{\tabcolsep}{4pt}
\begin{tabularx}{\textwidth}{Xrrr}
\toprule
Reader input & Pixel (P) & Token (T) & T$-$P \\
\midrule
\ours{}         & 60.9 & 53.0 & $-8.0$ \\
$\St$ only      & 62.1 & 51.8 & $-10.3$ \\
$\St$ only, W   & 67.0 & 57.1 & $-9.9$ \\
\lite{}         & 65.1 & 50.0 & $-15.1$ \\
\lite{}, W      & 64.5 & 55.2 & $-9.3$ \\
\bottomrule
\end{tabularx}
\end{minipage}
\end{table}

\begin{table}[!ht]
\centering
\small
\caption{Generative rendering PSNR (dB) at $448^2$ (vertical / horizontal, 48 photos each). Original unedited inputs fail placement in all 96 cases.}
\label{tab:photopsnr}
\begin{tabularx}{0.62\textwidth}{Xcc}
\toprule
Region, path & \ours{} & LatentUM\\
\midrule
Bands, P & 24.6 / 25.3 & 15.7 / 16.3\\
Bands, T & 22.5 / 23.0 & 14.7 / 15.4\\
Rest, T  & 24.7 / 23.6 & 15.6 / 16.1\\
\bottomrule
\end{tabularx}
\end{table}

\section{Maze Protocol, Hyperparameters, and Complete Strategy Breakdown}
\label{app:maze}

\textbf{Photo reader hyperparameters.}
Matched photo readers fine-tune Qwen3-0.6B-Base~\cite{qwen3} and the 2-layer GELU projector for three epochs (batch size 64, AdamW, peak learning rates $3\times10^{-5}$ for the backbone and $3\times10^{-4}$ for the projector, 150 warmup steps, cosine decay; group-wise input normalization chosen on \ours{}) on captioning, VQA, spatial questions, counting and object presence, excluding test photos and near-duplicates. VQAv2~\cite{vqav2} evaluates 26,333 questions on 5,000 validation images, CIDEr~\cite{cider} their captions, and POPE~\cite{pope} 9,000 questions.

\textbf{Maze planner lineage, data generation, and sampling budget.}
Keeping \ours{} frozen throughout, we first fine-tune Qwen3-0.6B-Base to read 117,454 COCO images (three epochs, 5,505 steps; filtering this list gives the 115,405 matched-reader set). We continue training for 19,500 steps on photo reading and editing (move, delete, recolor, add and complete). Both maze runs start from this checkpoint and fine-tune the full LLM, projector, row/column embeddings and write heads for 6,000 steps (Run~1: 3.4\,h on two RTX~4090 GPUs; Run~2: 2.8\,h on one RTX~PRO~6000). A program generates 122,397 initial board records of sizes $3\times3$ to $6\times6$ (122,111 distinct layouts) and encodes 40,000 initial and intermediate grids into a tile-type slot pool. During training we recombine same-type slots across boards and add distractor boards with probability 0.5. One-round targets $(\Zt_t,\text{instruction})\to(\text{action},\Zt_{t+1})$ require no human labels or teacher model. Detour evaluation uses 200 centered boards per size $n\in\{8,10,12,16\}$ with hole probability 0.38 and shortest path $d\ge\max(n,1.4m)$ (where $m$ is Manhattan distance and greedy walking fails), with zero training overlap; rollouts stop at the goal, a hole, or after $4d+40$ turns. Table~\ref{tab:mazebudget} summarizes per-run sample budgets.

\textbf{Complete nine-strategy, symbolic, and text comparisons.}
Table~\ref{tab:mazeall} reports all evaluated strategies on the 800 unseen detour mazes. Per-size averages for additional strategies are 92.0 / 73.2 / 64.8 / 38.5 (mean 67.1) for transcribing the board to symbols, 78.3 / 62.3 / 49.7 / 31.0 (mean 55.3, 1.2\% shortest paths) for 12 seeded random walks per board, and 64.5 / 18.5 / 4.0 / 0.5 (mean 21.9) for verbal search. Supplying an exact initial symbolic board lifts symbolic planning to 99.6\%. A text control with distant coordinates likewise reaches 96.4\% verbal walking and 95.2\% search given exact symbols versus 23.0\% and 27.8\% given images, showing that transcription errors drive the symbolic drop. Approximate token budgets per board including rereads are 50,000 for arrows, 20,000 for symbolic transcription, and 2,000 for verbal search. Within training-range coordinate offsets ($\le 5$ rows/columns, $d\le 18$: 155, 91 and 39 boards at sizes 8, 10 and 12), arrows score 99.7\%, 98.9\% and 100\% versus 92.9\%, 76.9\% and 67.9\% for model transcription. A dedicated full-rewrite run reached 94.0\% at $6\times6$ (vs.\ 80.2\% joint and 100\% locally) and 90.0\%, 36.5\%, 8.5\% and 0\% at sizes 8--16.

\begin{table}[!ht]
\centering
\small
\begin{minipage}[t]{0.47\textwidth}
\centering
\caption{Maze training samples per run (6,000 steps including repetition and augmentation).}
\label{tab:mazebudget}
\setlength{\tabcolsep}{3.5pt}
\begin{tabularx}{\textwidth}{Xrr}
\toprule
Training task category & /step & Total\\
\midrule
Reverse-BFS arrow planning & 14 & 84,000\\
Direct agent movement      & 14 & 84,000\\
Whole-state grid rewrite   & 14 & 84,000\\
Interactive board edits    &  6 & 36,000\\
Text, verbal search, symbols & 88 & 528,000\\
\midrule
\textbf{Total sampled examples} & \textbf{136} & \textbf{816,000}\\
\bottomrule
\end{tabularx}
\end{minipage}\hfill
\begin{minipage}[t]{0.50\textwidth}
\centering
\caption{Detour maze success (\%) per run across all 800 boards and the 200 largest $16\times16$ boards.}
\label{tab:mazeall}
\setlength{\tabcolsep}{3.5pt}
\begin{tabularx}{\textwidth}{X*{4}{r}}
\toprule
 & \multicolumn{2}{c}{All 800} & \multicolumn{2}{c}{$16\times16$}\\
\cmidrule(lr){2-3}\cmidrule(lr){4-5}
Strategy & R1 & R2 & R1 & R2\\
\midrule
\rowcolor{oursrow}
\textbf{Arrows in state} & \textbf{88.1} & \textbf{96.9} & \textbf{53.5} & \textbf{89.5}\\
Move agent               & 65.4 & 64.0 & 25.0 & 27.0\\
Rewrite grid             & 43.8 & 48.4 &  0.5 & 10.5\\
Self-transcribed grid    & 72.6 & 61.6 & 51.0 & 26.0\\
Oracle symbolic grid     & 99.9 & 99.4 & 99.5 & 98.5\\
Verbal search            & 20.9 & 22.9 &  0.0 &  1.0\\
Direct answer            & 19.5 & 21.5 &  0.0 &  0.0\\
Verbal walk              & 19.2 & 20.8 &  0.0 &  1.0\\
Compact search           & 12.5 &  9.4 &  0.0 &  0.0\\
\bottomrule
\end{tabularx}
\end{minipage}
\end{table}

\textbf{Mid-run board revisions.}
Table~\ref{tab:interrupt} tests revising written marks when externally requested board obstacles change mid-run across 300 boards (100 each at sizes 6, 8 and 12). A model given extra training on arrows and board updates reaches the goal on 99.0\% of boards after 2 changes and 98.0\% after 8, compared with 79.5\% and 66.2\% without it.

\begin{table}[!ht]
\centering
\small
\caption{Goal reached (\%) after externally requested mid-run board changes (100 boards each at sizes 6, 8, 12). First two rows average two runs; specialized rows use one run.}
\label{tab:interrupt}
\begin{tabularx}{0.66\textwidth}{Xrr}
\toprule
Strategy & 2 changes & 8 changes\\
\midrule
Arrows, joint training              & 79.5 & 66.2\\
Move agent, joint training          & 96.7 & 91.3\\
\rowcolor{oursrow}
\textbf{Arrows, specialized training} & \textbf{99.0} & \textbf{98.0}\\
Also label new vs.\ cleared cells   & 98.7 & 97.3\\
\bottomrule
\end{tabularx}
\end{table}

\section{Cross-Framework Controls for LatentUM-Vis-Plan}
\label{app:latmaze}

LatentUM-Vis-Plan~\cite{latentum} adapts LatentUM-Base (4B) to mazes of sizes 3--6. Because it packs an entire board into a fixed $448^2$ image (shrinking each square from $\sim 75$\,px at size 6 to 37\,px at size 12, versus 32\,px/cell in \ours{}) and differs in history retention, training trajectories and site selection, we evaluate it separately rather than attributing cross-framework gaps to the tokenizer.

\textbf{Sparse local updates and donor tiles.}
On 383 $8\times8$ boards (100 public + 300 random requiring $\ge 2$ moves, keeping action/state history and restricting early stopping), replacing only the vacated and entered $2\times2$ cells with donor tiles from another board matches full re-encoding within $-0.8$ points sampled ($[-3.1,1.6]$) and $-0.3$ greedy ($[-2.3,1.8]$), whereas repeating the initial board drops $\sim 39$ points (Table~\ref{tab:donor}). Retaining LatentUM's \emph{own} predicted content at just the two known changed cells while preserving all other cells lifts success on 100 random $8\times8$ boards (early stopping disabled) from 21\% to 39\% sampled ($[8,27]$) and 21\% to 43\% greedy ($[13,31]$; with early stopping enabled: 16\%$\to$32\% and 19\%$\to$33\%). On the 599 $8\times8$ history-cleared agent-swap boards of Table~\ref{tab:maze}(a), our planner (whose training included donor-assembled boards) scores 99.0\%/98.5\% (P) and 99.0\%/98.3\% (T), whereas LatentUM's continuous input scores 95.7\%/75.6\% (P/T), rising to 91.5\% with position correction (discrete feedback codes score 36.9\% P / 31.2\% T as initial inputs).

\textbf{Public VSP and 20\%-hole scaling controls.}
On 100 public VSP~\cite{vsp} layouts per size, one \ours{} arrow run solves all 600 (small layouts overlap training and greedy walking solves $\sim 94\%$), whereas LatentUM-Vis-Plan solves 99\% on sizes 3--6 and drops to 46\%/20\% (reach goal) and 29\%/17\% (also stop) on out-of-range sizes 7--8 (Table~\ref{tab:vsp}). On 100 random 20\%-hole boards per size (Table~\ref{tab:other}), even supplying true re-encoded boards sees LatentUM-Vis-Plan drop from 80\% at $8^2$ to 11\%--13\% at $12^2$, showing that regeneration error alone does not account for its scaling drop (on those same boards, our agent-moving runs score 99\%, 99\% and 100\%, while greedy walking scores 88\%, 83\% and 81\%).

\begin{table}[!ht]
\centering
\small
\begin{minipage}[t]{0.49\textwidth}
\centering
\caption{LatentUM-Vis-Plan on 383 $8\times8$ boards: goal reached (\%, sampled / greedy).}
\label{tab:donor}
\setlength{\tabcolsep}{4pt}
\begin{tabularx}{\textwidth}{Xrr}
\toprule
Supplied feedback & Sampled & Greedy\\
\midrule
Re-encode true board     & 79.6 & 79.9\\
Two cells, true board    & 79.1 & 79.6\\
Donor at same site       & 77.8 & 79.4\\
\rowcolor{oursrow}
Donor at another site    & 78.9 & 79.6\\
Donor + pos.\ correction & 78.3 & 79.6\\
Repeat initial board     & 40.7 & 41.3\\
\bottomrule
\end{tabularx}
\end{minipage}\hfill
\begin{minipage}[t]{0.48\textwidth}
\centering
\caption{LatentUM-Vis-Plan on 100 random boards/size (20\% holes, sampled / greedy; goal reached \%).}
\label{tab:other}
\setlength{\tabcolsep}{4pt}
\begin{tabularx}{\textwidth}{X*{3}{c}}
\toprule
Condition & $8^2$ & $10^2$ & $12^2$\\
\midrule
Generated feedback          & 16/19 & 9/9   & 4/5\\
Suppress early stop         & 21/21 & 13/10 & 6/8\\
Also change rendering style & 29    & 11    & 8\\
Initial board, suppress stop& 38/37 & 15/15 & 8/8\\
True board, suppress stop   & 80/80 & 30/26 & 11/13\\
\bottomrule
\end{tabularx}
\end{minipage}
\end{table}

\begin{table}[!ht]
\centering
\small
\caption{Our evaluation of LatentUM-Vis-Plan on public VSP layouts (100 per size, one sampled rollout).}
\label{tab:vsp}
\begin{tabularx}{0.72\textwidth}{X*{6}{r}}
\toprule
Criterion / Side length & 3 & 4 & 5 & 6 & 7 & 8\\
\midrule
Reach goal & 99 & 99 & 99 & 99 & 46 & 20\\
Also stop  & 99 & 99 & 97 & 97 & 29 & 17\\
\bottomrule
\end{tabularx}
\end{table}

\end{document}